\documentclass{article}

\PassOptionsToPackage{numbers,compress}{natbib}
\usepackage[preprint]{neurips_2026}

\usepackage[utf8]{inputenc}
\usepackage[T1]{fontenc}
\usepackage{hyperref}
\usepackage{url}
\usepackage{booktabs}
\usepackage{amsfonts}
\usepackage{amsmath}
\usepackage{amssymb}
\usepackage{nicefrac}
\usepackage{microtype}
\usepackage{xcolor}
\usepackage{graphicx}
\usepackage{subcaption}
\usepackage{enumitem}
\usepackage{multirow}
\newcommand{\xv}{\mathbf{x}}
\newcommand{\vv}{\mathbf{v}}
\newcommand{\key}{\mathbf{m}}
\newcommand{\content}{\mathbf{c}}
\newcommand{\K}{\bar{\mathbf{m}}}
\newcommand{\R}{\mathbb{R}}
\newcommand{\method}{SESAME} % name of the method in result tables: change it here

\title{This Person Does Not Exist:\\Synthetic-Subject Augmentation for Cross-Subject EEG Decoding}

\author{%
  Philippe Forest$^{1}$ \quad Giulia Lioi$^{1}$ \quad Mai Quyen Pham$^{1}$ \quad Adrien Merlini$^{1}$ \quad Javen Shi$^{2}$\\[0.4em]
  {\small $^{1}$IMT Atlantique, France \quad $^{2}$Australian Institute for Machine Learning, University of Adelaide, Australia}
}

\begin{document}

\maketitle

\begin{abstract}
Models trained for EEG-to-image decoding typically lose about half of their accuracy when they are evaluated on subjects they were not trained on.
In this work, we look inside one such decoder, ATM, in order to understand how it relies on subject identity while processing signals from different subjects. To do so, we split each trial into the subject's mean event-related potential (ERP) over all images and an image-dependent residual, and show that ATM reads image content conditionally on this mean ERP.
We use activation patching to trace this conditioning through electrode attention and feed-forward gates, which we find to be largely private to each training subject. Because of this, the mean ERP of a new subject finds no matching set of gates, which in turn generates a mean displacement of the embeddings that drives most of the accuracy loss on new subjects. Building on this diagnosis, we introduce SESAME (SynthEtic-Subject Augmentation with Mean ERPs), a new method of data augmentation that simulates training on synthetic subjects, making the model more resistant to test trials with unknown mean ERP.
Without any data from the test subject, SESAME raises leave-one-subject-out top-1 accuracy on THINGS-EEG2 from 35.3\% to 54.0\%, 17 points above the best published inductive method.
\end{abstract}

\section{Introduction}
\label{sec:intro}

Decoding visual perception from brain activity is a central goal of neuroscience and has been the focus of much recent work. EEG is a particularly attractive modality for this purpose, since it is non-invasive, fast and inexpensive.
In the now-standard EEG-to-image retrieval setting~\citep{gifford2022things}, an encoder maps each EEG response into the embedding space of a pretrained vision model, and the decoded image is the closest candidate in that space~\citep{song2024nice,li2024atm,wu2025ubp,zhang2025neurobridge,du2025shallow}.
When the encoder is trained and tested on the same person, this approach now exceeds 80\% top-1 accuracy in 200-way retrieval on THINGS-EEG2~\citep{du2025shallow}.
On a person left out of training, however, the best published inductive methods remain below 37\%~\citep{jiang2026samga,yadav2026svtl,zuo2026chorus}, and higher numbers are only reached by methods that adapt to the new subject's unlabeled test recordings~\citep{cui2026score,chen2026hstta,zuo2026chorus}.

This gap is rooted in inter-subject variability: skull geometry, cortical folding and electrode placement give each person a different mapping from neural sources to scalp potentials~\citep{onton2006imaging,lotte2018review}.
Most methods therefore treat subject identity as a nuisance, which they try to remove by aligning input statistics~\citep{he2020euclidean,zanini2018transfer}, adding invariance losses~\citep{ganin2016domain,ozdenizci2020adversarial,yadav2026svtl}, giving each subject private parameters~\citep{defossez2023speech,li2024atm}, or erasing identity from the learned representation~\citep{lin2026identitytrap,belrose2023leace}.
Representational audits confirm that identity explains a large share of the variance of EEG embeddings~\citep{lin2026identitytrap}.
Nevertheless, they do not tell us how a trained decoder actually uses this information, and what exactly a new subject is missing.

\begin{figure}[t]
  \centering
  \includegraphics[width=\linewidth]{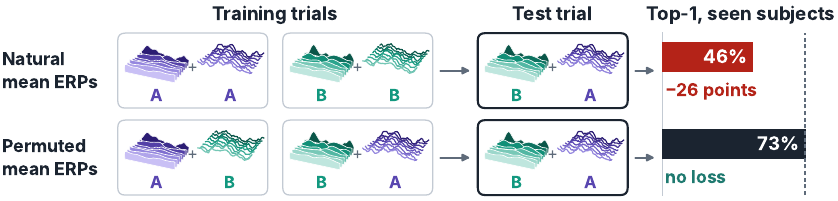}
  \caption{Mean-ERP swaps on seen subjects. Each trial is drawn as its subject's mean ERP (solid waves) plus an image residual (empty waves). When we decode subject A's residual under subject B's mean ERP, a model trained on natural trials loses 26 points, whereas a model trained with mean ERPs permuted across subjects does not lose accuracy.}
  \label{fig:swaps}
\end{figure}

In this work, we answer this question by opening a trained decoder.
We start from a simple decomposition of the inputs: every trial is the sum of the subject's average event-related potential over all images, which we call its \emph{mean ERP}, and an image-dependent residual.
Because the mean ERP carries no information about any particular image, this decomposition turns subject identity into an input that we can swap, edit or remove while leaving the image signal untouched.
By swapping mean ERPs between subjects, we find that ATM~\citep{li2024atm} reads the residual conditionally on the mean ERP (Fig.~\ref{fig:swaps}).
Using activation patching, we then follow this conditioning through ATM block by block (Fig.~\ref{fig:sites}).
We discover that electrode self-attention computes a spatial filter from the mean ERP and broadcasts it to every electrode token, where it sets the operating points of the feed-forward GELU units.
As a result, each training subject opens its own, largely private set of gates, which in turn selects a dedicated linear readout of image content. The mean ERP of a new subject, on the contrary, opens no matching set, which results in a shift in the mean position of its embeddings relative to the mean position of the cloud of image embeddings.

Since the readout behaves like a lookup table indexed by the mean ERPs of the nine training subjects, we mitigate the overfitting of the model to these nine entries by filling this table with many more synthetic mean ERPs to improve the capacity of the encoder to generalize to new subjects.
During training, we average the residuals of each image across the training cohort to produce clean image signals, and we pair them with random mean ERPs drawn from a matrix-normal generative distribution obtained from the collected mean ERPs of the training subjects. Additionally, we compute a constant residual vector from training data and subtract it at test time to correct for the remaining mean offset that new subjects' embeddings have in common. We call this method \method (SynthEtic-Subject Augmentation with Mean ERPs).
We show that the resulting model relies less on private gates and produces an embedding distribution more aligned to the image embeddings for unseen subjects. This translates directly to a significant increase in performance: on every held-out subject of THINGS-EEG2, our method reaches the highest top-1 and top-5 accuracy, improving over the best published inductive results by 17.4 and 17.9 points on average, respectively.

Our contributions are the following:
\begin{enumerate}[leftmargin=*,itemsep=1pt,topsep=2pt]
\item \textbf{Causal analysis of subject identity.} By intervening on the mean ERP, we show that ATM decodes image content conditionally on it. We trace this conditioning from an electrode-attention broadcast to GELU gates that are largely private to each training subject, and we explain the failure on new subjects by the absence of matching gates.
\item \textbf{Synthetic-subject augmentation.} Guided by these findings, we propose \method, a training scheme that pairs cohort-averaged residuals with mean ERPs sampled from a parameter-free random-effects model, together with a test-time correction estimated from training data only.
\item \textbf{Inductive state of the art.} On THINGS-EEG2, \method{} reaches 54.0\% top-1 and 83.5\% top-5 accuracy in ten-fold leave-one-subject-out 200-way retrieval, 17 points above the best published inductive method, without using any data from the test subject.
\end{enumerate}

\section{Related work}
\label{sec:related}

\paragraph{EEG-to-image decoding.}
Early work classified EEG responses into a fixed set of image categories with subject-specific models~\citep{spampinato2017deep,du2023bravl}.
Large rapid-presentation datasets~\citep{gifford2022things,grootswagers2022things} then made zero-shot retrieval possible: NICE~\citep{song2024nice} established contrastive alignment between EEG and frozen CLIP image features~\citep{radford2021clip}, and later work improved the encoder~\citep{li2024atm}, the image targets~\citep{wu2025ubp,du2025shallow,zheng2026brainhive} and the augmentations~\citep{zhang2025neurobridge}.
These methods are often developed for the within-subject setting primarily, and they lose most of their accuracy on a subject left out of training (Table~\ref{tab:main}).

\paragraph{Cross-subject EEG-to-image decoding.}
To generalize to new subjects without any test data, inductive methods add multi-granularity targets with subject routing (SAMGA~\citep{jiang2026samga}), structured targets with an MMD penalty (SVTL~\citep{yadav2026svtl}), cross-subject mixing of raw EEG~\citep{forest2026gala,choi2026subjectinvariant}, per-subject normalization with a global branch for unseen subjects~\citep{kim2026cross}, or cross-subject trial averaging~\citep{zuo2026chorus}.
A second family calibrates the decoder on a few labeled trials of the new subject~\citep{kneeland2025enigma,scotti2024mindeye2}.
Transductive methods, in contrast, adapt to the new subject's unlabeled test batch, which they re-center, whiten or rotate~\citep{huang2026sattc,cui2026score,chen2026hstta,zuo2026chorus,forest2026gala}; they reach high accuracies, but need a batch of test recordings before they can decode.
CHORUS and SCORE both observe that the outputs of a new subject differ mainly by a shift and a rotation; in this work, we trace this shift back to its origin inside the encoder, and we successfully mitigate it for the first time without the need for any test data.

\paragraph{Inter-subject variability.}
Inter-subject variability has long been identified as the main obstacle to BCI systems that work without calibration~\citep{jayaram2016transfer,lotte2018review}.
Transfer across subjects is usually obtained by aligning input covariances~\citep{he2020euclidean,zanini2018transfer,rodrigues2019rpa}, by adapting normalization statistics~\citep{li2018adabn,kobler2022spdbn}, or by mapping subjects into a common space with subject-specific transforms fitted on shared stimuli~\citep{haxby2011common,chen2015srm}, all of which need data from the new subject.
Other methods learn subject-specific layers~\citep{defossez2023speech,benchetrit2024brain,scotti2024mindeye2}, which hold no trained parameters for a new subject, or domain-invariant features~\citep{ganin2016domain,ozdenizci2020adversarial}.
Individual differences in ERP morphology are well documented~\citep{luck2014erp,gibson2022variability} and stable enough to support EEG biometrics~\citep{armstrong2015brainprint,ruizblondet2016cerebre}. In line with our ERP-removal experiment, Ripoll et al.~\citep{ripoll2026disentangling} report that removing average onset responses hurts within-subject ATM decoding.

\paragraph{Mechanistic interpretability.}
Mechanistic interpretability seeks to explain the behavior of a trained network by the computations of its internal components~\citep{elhage2021framework}.
Its main tool is activation patching: the activation of one component is replaced by the value it takes on another input, and the change in the output measures the causal role of this component~\citep{vig2020causal,zhang2024patching}.
In language models, this technique has located where factual associations are stored~\citep{meng2022rome} and has isolated complete circuits~\citep{wang2023ioi}, while feed-forward layers have been described as key--value memories~\citep{geva2021ffn}, a reading that we adopt for ATM.
The interpretation of neural decoders, in comparison, has mostly remained correlational: it relies on the weights and patterns of linear models~\citep{haufe2014interpretation}, on representational similarity~\citep{kriegeskorte2008rsa,kornblith2019cka}, and on linear probes that measure subject identity in the embeddings and sometimes erase it~\citep{lin2026identitytrap,belrose2023leace}.
Causal interventions are still rare: Csaky et al.~\citep{csaky2023group} ablate the learned subject embeddings of a group-level MEG decoder, and recent work applies sparse autoencoders to EEG foundation models~\citep{lehnschioler2026sae} and activation patching to a brain-to-speech decoder~\citep{maghsoudi2026speech}, without studying subject identity.
To our knowledge, our analysis is the first to follow subject identity through a neural decoder, from its input to its output.

\paragraph{Synthetic domains.}
Perturbing domain statistics is a standard route to out-of-distribution generalization, from mixup~\citep{zhang2018mixup} and MixStyle~\citep{zhou2021mixstyle} to DSU~\citep{li2022dsu} and domain randomization~\citep{tobin2017domain}.
For EEG, augmentations already include electrode rotations~\citep{krell2017rotational,rommel2022augmentation} and mixing between trials or subjects~\citep{kostas2020thinker,wang2024dmmr}, which interpolate between the subjects of the training set.
Our synthetic subjects apply the same idea at the level of the population, since we sample mean ERPs from a matrix-normal random-effects model~\citep{laird1982random,dawid1981matrix} fitted to those of the training subjects.
Separable covariances over electrodes and time are a standard model of MEG and EEG noise~\citep{demunck2002stationary,bijma2005kronecker}. Here, we use them to describe how mean ERPs vary from one subject to the next.

\section{Subject identity inside ATM}
\label{sec:analysis}

In this section, we apply mechanistic interpretability techniques to ATM in order to understand how it relies on subject identity in its processing. We first turn identity into an input that we can intervene on (Sec.~\ref{sec:setting}) and measure its causal effect on decoding (Sec.~\ref{sec:effect}).
We then follow trials through ATM block by block (Secs.~\ref{sec:sites}--\ref{sec:gates}), in order to understand precisely which mechanisms fail to generalize on new subjects (Sec.~\ref{sec:new}).

\subsection{Setting}
\label{sec:setting}

\paragraph{Problem formulation.}
Let $\xv_{s,i}\in\R^{C\times T}$ denote the EEG response of subject $s\in\mathcal{S}$ to image $i$, and $\vv_i\in\R^d$ the embedding of image $i$ by a frozen vision model.
We train an encoder $f_\theta:\R^{C\times T}\to\R^d$ contrastively on the training subjects $\mathcal{S}$, so as to align $f_\theta(\xv_{s,i})$ with $\vv_i$, and we test it on a new subject $s^*\notin\mathcal{S}$ by ranking candidate images by cosine similarity.

\paragraph{Mean ERPs.}
We define the mean ERP of subject $s$ as its average response over its $n_s$ training images, and the residual as what remains:
\begin{equation}\label{eq:key}
\xv_{s,i} = \key_s + \content_{s,i},\qquad \key_s = \frac{1}{n_s}\sum_{i}\xv_{s,i}.
\end{equation}
Since it is averaged over thousands of images, the mean ERP carries no information about any specific image, and we write $\K$ for the training average of the mean ERPs.
Because the decomposition is exact, we can swap, edit or remove the mean ERP while the image-dependent signal stays fixed.
In THINGS-EEG2, images are shown at 5\,Hz, and the mean ERP is dominated by the steady-state visual evoked response~\citep{norcia2015ssvep}: the differences between subjects are almost entirely periodic at 200\,ms.

\paragraph{ATM.}
ATM~\citep{li2024atm} treats the 250-sample time course of each electrode as a token and applies a single transformer block across the 63 electrode tokens, made of self-attention, a normalization and a feed-forward layer with 256 GELU units.
A temporal and a spatial convolution, each followed by an ELU, then pool the tokens, and a projection head finally produces the final embedding after applying a linear layer, a residual block $h+W_2\,\mathrm{GELU}(W_1h)$ and a LayerNorm.

\paragraph{Re-centered accuracy.}
Several of our interventions displace all the embeddings of a subject by a common vector, which lowers retrieval accuracy even when the positions of the embeddings relative to each other are intact (Sec.~\ref{sec:new}).
To tell these two effects apart, we report a \emph{re-centered} top-1 accuracy next to the standard one: we L2-normalize the 200 query embeddings of the subject, subtract their mean, add the mean of the training image embeddings, and then rank the candidate images by cosine similarity as usual.
Re-centered accuracy thus measures what the decoder would retrieve if the cloud of the subject were centered where the image embeddings are. Since it uses the unlabeled test queries of the subject, we use it only as a diagnostic in this section, and never to evaluate our method.

\subsection{Causal effect of the mean ERP}
\label{sec:effect}

We first use targeted input edits to measure how the mean ERP affects the predictions of ATM. We train a model on natural trials of the nine training subjects, and evaluate it on trials of these seen subjects, with the mean ERP replaced by that of another seen subject:
\begin{equation}\label{eq:swap}
\xv_{s\leftarrow s',i} = \key_{s'} + \content_{s,i},\qquad s'\neq s.
\end{equation}
In these conditions, the model loses more than a third of its accuracy, from 72.5\% to 46.3\%, even though the image-dependent signal is unchanged. We then train a model with mean ERPs permuted consistently from the start: the trials of subject 1 always receive the mean ERP of subject 2, and so on for every subject. We then evaluate performance on the same consistently swapped input. In this setting, the model decodes as well as the unperturbed model on seen subjects, which shows that any consistent pairing can serve as an index, and suggests that the model mainly uses the mean ERP to recognize which subject a trial comes from, whatever its waveform looks like.
This interpretation is qualified by the fact that the permuted model is nevertheless worse on new subjects (30.1\% against 34.8\%, lower on 8 of 10 folds), which suggests that the natural mean ERP carries information that the permutation destroys.
Finally, a model trained and tested with every mean ERP subtracted loses 7 points on seen subjects. On a new subject, this requires subtracting the subject's mean over its test trials, and falls 9 points short of the standard model re-centered with the same trials.
The decoder therefore reads image content conditionally on the mean ERP, in a way that appears mostly index-based for trained-on subjects, while the natural mean ERP helps the decoding of new subjects.

\subsection{Localization}
\label{sec:sites}

\begin{figure}[t]
  \centering
  \includegraphics[width=\linewidth]{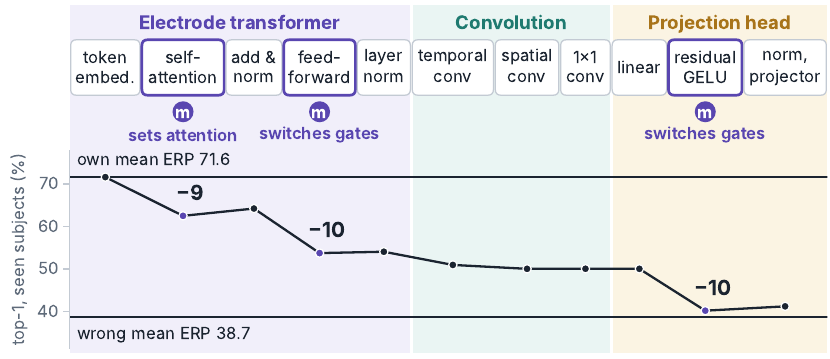}
  \caption{Causal tracing reveals where ATM uses the mean ERP. The model processes trials from a seen subject, with the mean ERP swapped from another one. We restore the activation produced by the true subject mean ERP one block at a time. $m$: blocks that rely on the mean ERP, as shown by the sharp drops in accuracy.}
  \label{fig:sites}
\end{figure}

To find where ATM uses the mean ERP, we use causal tracing~\citep{meng2022rome}: the model runs on a corrupted input, and we restore the clean activation at one site at a time to see how much of the lost accuracy this site recovers. We decode a seen subject under the mean ERP of another training subject and restore, at the output of one block at a time, the mean activation that the true subject's own mean ERP produces there.
If all the blocks up to the restoration point only used the mean ERP as a constant offset, we should recover all the accuracy lost so far. Any remaining loss therefore measures how differently the previous blocks processed image content under the wrong mean ERP, leading to a degradation in performance.
As Figure~\ref{fig:sites} shows, three blocks lose about 10 points to the wrong mean ERP, namely electrode self-attention, the feed-forward layer of the transformer and the residual GELU block of the head, whereas the convolutions, the normalizations and the linear layer lose little: between these three sites, the mean ERP simply propagates additively. We now examine these three sites in turn, to shed light on how exactly they process the mean ERP response. 

\subsection{Electrode attention}
\label{sec:attention}

The attention map of ATM over electrodes turns out to be nearly independent of the image, while it differs markedly from one subject to the next.
Maps computed from the mean ERP alone correlate almost perfectly with per-image maps ($r=.98$), and replacing per-image attention with one fixed map per subject, derived from its mean ERP, leaves decoding unchanged. Appendix~\ref{app:attention} shows visualizations of attention patterns for a sample of subjects and images. Attention thus acts as a small network that turns the mean ERP of a subject into a $63\times63$ spatial filter with little processing of image-relevant content.
In doing so, it also broadcasts the mean ERP: most of the subject-specific variance of the attention output is a single vector shared by all electrode tokens, which carries the posterior mean ERP to anterior electrodes, where the raw mean ERP is nearly flat. This allows all electrodes to benefit from the subject identity information and use it for later processing. This learned spatial filter transfers poorly beyond the training subjects: when we leave the trials of a new subject untouched and only compute attention from the training average $\K$ instead of the subject's own mean ERP, re-centered top-1 accuracy drops from 48.7\% to 45.8\% on three seeds ($p=.03$), showing that the filter derived from an unseen mean ERP is only slightly better than a generic one. Standard accuracy also hardly registers this difference (32.9\% against 32.0\%), because it is dominated by the displacement of the embeddings that we describe in Section~\ref{sec:new}.

\subsection{Feed-forward gates}
\label{sec:gates}

Each electrode token $h$ then passes through the feed-forward layer $y=W_2\,\mathrm{GELU}(W_1 h+b_1)$, where the mean ERP gains leverage over the processing. We call a (unit, electrode) pair \emph{open} when the slope of the GELU exceeds 0.5 at the mean pre-activation of the subject.
Roughly two thirds of the pairs never open for any subject. Among the third of pairs that open for at least one subject, two thirds open for that subject alone, as shown in Figure~\ref{fig:gates}.
We turn this observation into a concrete intervention by replacing, for each training subject separately, the GELUs by their tangent at the mean pre-activation $\bar{p}_s$ of the subject:
\begin{equation}\label{eq:tangent}
\mathrm{GELU}(p)\approx\mathrm{GELU}(\bar{p}_s)+\mathbf{g}_s\odot(p-\bar{p}_s),\qquad \mathbf{g}_s=\mathrm{GELU}'(\bar{p}_s).
\end{equation}
This operation leaves decoding intact (81.0\% against 81.4\% re-centered top-1 accuracy on seen subjects over ten folds), showing that, for a given subject, the FFN layer roughly acts on image content as a linear map $W_2\,\mathrm{diag}(\mathbf{g}_s)\,W_1$ whose gates $\mathbf{g}_s$ are selected by the mean ERP.

The same picture holds for the rest of the network: 
replacing all four nonlinearities that follow attention (the feed-forward GELU, the two ELUs of the convolutional stem, and the GELU of the head) by their tangents at the mean of the subject barely affects re-centered top-1 accuracy (81.4\% to 78.0\%). After the attention step, ATM therefore behaves almost like one linear map per subject. This matches previous results of the literature, showing that EEGProject, a simple MLP, outperforms more complex encoders on intra-subject decoding~\citep{wu2025ubp}. Our analysis reveals that ATM applies the same kind of simple linear mapping, only separately to each training subject. 

\subsection{New subjects}
\label{sec:new}

\begin{figure}[t]
  \centering
  \includegraphics[width=\linewidth]{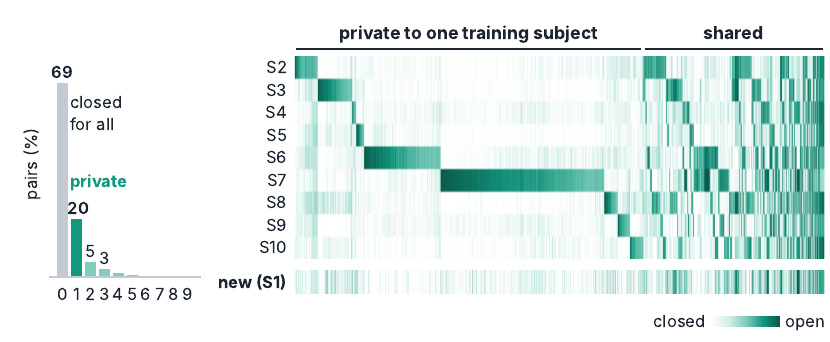}
  \caption{Feed-forward gates by subject. Left: share of the 16,128 (unit, electrode) pairs by the number of training subjects that open them. Among the gates that open, two thirds open for one subject only. Right: average gate value for the 31\% of pairs that open for at least one training subject.}
  \label{fig:gates}
\end{figure}

After describing how ATM exploits the mean ERP of a training subject, we now turn to new subjects.
We find that their mean ERPs open fewer gates than those of training subjects, and that these gates come mostly from the shared set: in Figure~\ref{fig:gates}, the held-out subject opens 29\% of the shared pairs but only 5\% of the private ones. Moreover, the gates they do open contribute very little. To measure it, we close every gate of the feed-forward layer: the layer then only writes the constant vector it produces at the mean input of the subject, and image content reaches the convolutions through the skip connection alone. For a training subject, closing the gates costs 6.0 points of re-centered top-1 accuracy (80.9\% to 75.0\%); for a new subject, it costs 1.0 point (48.3\% to 47.3\%). Additionally, simply replacing the mean ERP of a new subject with the training average $\K$ improves accuracy (33.4\% to 40.0\%).
These experiments together suggest that while the FFN gates behave like a lookup table indexed by the mean ERPs of the nine training subjects, ATM is still capable of decoding trials with an unseen mean ERP far above chance level. How exactly ATM generalizes to unseen mean ERPs is outside the scope of our investigation and remains an open avenue of research.

We instead limit ourselves to observing the output of ATM on trials from an unseen subject. First, the semantic geometry of a new subject's embeddings is largely preserved, as their linear CKA~\citep{kornblith2019cka} with the image embeddings is close to that of seen subjects (.73 against .75). This suggests that a rotation could align the embedding cloud of the new subject with the image embeddings, as recent work has shown~\citep{cui2026score,zuo2026chorus}. We find, however, that part of the misalignment is a shift of the whole cloud: one constant vector accounts for a third of the squared distance between the embeddings of a new subject and the images. Simply removing this offset, using the mean of the subject's test embeddings, raises top-1 accuracy from 33.4\% to 48.9\% (Appendix~\ref{app:drift}). Following this re-centering, an additional rotation fitted on labeled trials of the new subject raises it further to 71.9\%, which shows that, together, the mean shift and the rotation mismatch explain most of the geometrical misalignment of new subjects.

\section{Synthetic-subject augmentation}
\label{sec:method}

\begin{figure}[t]
  \centering
  \includegraphics[width=\linewidth]{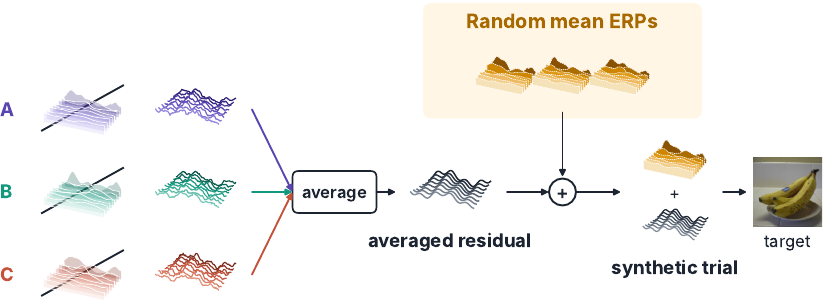}
  \caption{Synthetic-subject trials. The nine training subjects' residuals for one image are averaged and combined with randomly drawn mean ERPs.}
  \label{fig:method}
\end{figure}

The analysis of Section~\ref{sec:analysis} suggests a simple picture for ATM's generalization failure mode: the model decodes training subjects well because their mean ERP indexes a set of gates that the readout has learned for that specific subject, whereas the mean ERP of new subjects indexes nothing specific that the readout can use. \method{} mitigates this issue by feeding the readout with far more mean ERPs than the nine available, so that its gates come to cover a whole region of the space of potential mean ERPs.

\paragraph{Synthetic trials.}
Each training batch holds the trials of all training subjects for every image it contains. Inside each batch, we build synthetic trials on the fly (Fig.~\ref{fig:method}): for image $i$, we begin by averaging the image residuals across the nine training subjects (36 repetitions in total) to produce clean image residuals with little noise, and we add $N=6$ independent random mean ERPs to each of them:
\begin{equation}\label{eq:synth}
\tilde{\xv}_{i,v} = \tilde{\key}_v + \bar{\content}_i,\qquad \bar{\content}_i = \frac{1}{|\mathcal{S}|}\sum_{s\in\mathcal{S}}\content_{s,i},\qquad v=1,\dots,N.
\end{equation}
We then treat each synthetic trial exactly like a real one and align it with the image embedding $\vv_i$ through the same contrastive loss. The real trials stay in the batch, and keep their natural mean ERPs.

\paragraph{Random-effects mean ERPs.}
We model a new mean ERP as a draw from a population distribution, $\tilde{\key}=\K+G$, with $G$ matrix-normal over electrodes and time:
\begin{equation}\label{eq:mn}
G = \alpha\,L_e Z L_t^\top,\qquad L_eL_e^\top=\Sigma_e\propto\sum_{s} D_sD_s^\top,\qquad L_tL_t^\top=\Sigma_t\propto\sum_{s} D_s^\top D_s,
\end{equation}
where $D_s=\key_s-\K$ are the training deviations, $Z$ is a standard normal $63\times250$ matrix, and $\alpha$ sets $\mathbb{E}\|G\|_F^2$ to the mean of $\|D_s\|_F^2$ (Appendix~\ref{app:keysize} compares this choice with tuned scales).

\paragraph{Residual centering vector.}
Even for models trained with the mean ERP augmentation process, we empirically observe that a residual offset still exists between the mean embeddings for synthetic trials and images. We remove the shared part of this shift with a simple correction: once training is over, we compute, on training data only, the mean output under the training average $\K$ minus the mean image embedding:
\begin{equation}\label{eq:fixed}
\mathbf{u} = \frac{1}{n}\sum_{i=1}^{n} f_\theta(\K+\bar{\content}_i)-\bar{\vv},
\end{equation}
where the average runs over all $n=16{,}540$ training images.
At test time, we simply subtract the residual centering vector $\mathbf{u}$ from each query embedding. As the analysis of Section~\ref{sec:new} predicts, $\mathbf{u}$ is well aligned with the true shifts of new subjects (cosine $.77$).

\paragraph{Training.}
We train in two stages: during the first 50 epochs, the encoder sees real trials only, to learn the mapping between natural mean ERP and image content as easily as possible. We then train further for 30 additional epochs with the synthetic trials of Eq.~\eqref{eq:synth} added to every batch.
Besides synthetic trials, our training regime combines four components inspired by previous literature to help stabilize training and improve accuracy. Their individual contributions are analyzed in Section~\ref{sec:ablations}.

\paragraph{SubjectMix.}
We adopt the batch construction and the regularization of GALA~\citep{forest2026gala}. Each batch groups the trials of the nine training subjects for each of its images, and a multi-positive InfoNCE loss~\citep{khosla2020supcon} treats them all as positives of this image. SubjectMix then replaces each real trial by its mixture $\lambda\,\xv_{s,i}+(1-\lambda)\,\xv_{s',i}$ with the trial of another training subject $s'$ for the same image, with $\lambda\sim\mathrm{Beta}(0.5,0.5)$.

\paragraph{Alignment heads.}
SAMGA~\citep{jiang2026samga} aligns EEG with several layers of one vision model, and Brain-HiVE~\citep{zheng2026brainhive} fuses several vision models into one target. We keep the idea of several targets in a simpler form: five separate heads read the output of a shared ATM trunk, with each head trained with its own contrastive loss against a given layer of a frozen vision model (Sec.~\ref{sec:implementation}). At test time, we simply sum the cosine scores of the five heads.

\paragraph{Scalp rotations.}
Krell and Kim~\citep{krell2017rotational} augment EEG by rotating the electrode montage and interpolating the signals at the rotated positions, which simulates a cap placed differently on the head. We use this augmentation with rotations about the three axes and spherical-spline interpolation~\citep{perrin1989spherical}: we draw three Euler angles uniformly in $[-16^\circ,16^\circ]$, rotate the electrode positions on the sphere fitted to the montage, and compute the $63\times63$ matrix $W$ that interpolates the signals from the original positions to the rotated ones.
Since electrodes at the rim of the cap are extrapolated, which can amplify the signal, we shrink the rows of $W$ whose $\ell_1$ norm exceeds 1.6 toward those of the identity, and then $W$ as a whole until its spectral norm is at most 2.
We draw 256 such matrices once, and we apply a random one to half of the trials, real and synthetic alike.

\paragraph{Concept-level loss.}
At test time, the unseen concepts are ranked according to the summed score of the five heads. We add a second loss on the synthetic trials, which ranks each of them against all training concepts with the summed score. For a synthetic trial of image $i$, let $\bar{s}_{ij}$ denote the cosine similarity between its embedding and the embedding of image $j$, averaged over the five heads. The candidate set $\mathcal{B}_i$ holds image $i$, the images of the batch, and one image drawn at random from each of the 1,489 training concepts that are not held out for monitoring (Sec.~\ref{sec:dataset}), without the other images of the concept of $i$. The loss is then
\begin{equation}\label{eq:concept}
\mathcal{L}_{\mathrm{concept}} = -\log\frac{\exp(\bar{s}_{ii}/\tau)}{\sum_{j\in\mathcal{B}_i}\exp(\bar{s}_{ij}/\tau)},
\end{equation}
where $\tau$ is a learned temperature initialized at 0.05.

\section{Experiments}
\label{sec:experiments}

\subsection{Dataset and evaluation}
\label{sec:dataset}

THINGS-EEG2~\citep{gifford2022things} contains EEG recordings from ten subjects (63 electrodes) who viewed images in a rapid stream at 5\,Hz (100\,ms image, 100\,ms blank). Each trial consists of a one-second window after the image onset, sampled at 250\,Hz. We apply the standard preprocessing pipeline used by previous work~\citep{song2024nice,li2024atm}.
For training, we use 16,540 images of 1,654 concepts, whose 4 repetitions we average into one trial per image and subject; for testing, we use one image from each of 200 unseen concepts, and average its 80 repetitions into one query per image.
We report 200-way top-1 and top-5 accuracy under ten-fold leave-one-subject-out (LOSO) evaluation, in which we train on nine subjects and test on the tenth, always at the last epoch of a fixed schedule.

\subsection{Implementation details}
\label{sec:implementation}

We use ATM~\citep{li2024atm} as the encoder, with one learned token shared by all subjects (Appendix~\ref{app:training}).
Several heads on a shared trunk produce 128-dimensional embeddings, each aligned with the mean-pooled intermediate features of a frozen vision model, and the main head targets InternViT-6B layer 28~\citep{chen2024internvl}.
In both stages, we train with a multi-positive InfoNCE loss on stimulus-grouped batches~\citep{khosla2020supcon}, in which every image appears together with the trials of all nine training subjects. We use AdamW with a learning rate of $3\times10^{-4}$, pairwise SubjectMix with $\lambda\sim\mathrm{Beta}(0.5,0.5)$ and scalp rotations on half of the trials.
The first stage trains for 50 epochs on real trials only, with batches of 1,024 trials (113 unique images), a constant learning rate, and two linear auxiliary heads that target the feature space of OpenCLIP ViT-bigG-14 layer 27~\citep{cherti2023openclip} and InternViT-6B layer 20.
The second stage then adds synthetic trials for 30 epochs, with 56 unique images per batch, each matched to 9 real and 6 synthetic trials. We use a cosine learning-rate decay, and a concept-level loss with weight 0.5 on the synthetic trials.
In this stage, the four auxiliary heads are linear-residual, have weight 0.7, and target InternViT-6B layer 31, ViT-bigG-14 layer 27, ViT-H-14 layer 10 and DINOv2-giant layer 16~\citep{oquab2024dinov2}.
One fold trains in about 50 minutes on a single NVIDIA RTX 3080.

\subsection{Main results}
\label{sec:main-results}

\begin{table}[t]
  \caption{Inductive leave-one-subject-out 200-way retrieval on THINGS-EEG2 (\%).}
  \label{tab:main}
  \centering
  \small
  \setlength{\tabcolsep}{3.6pt}
  \begin{tabular*}{\textwidth}{@{\extracolsep{\fill}}llccccccccccc@{}}
    \toprule
     & & \multicolumn{10}{c}{Held-out subject} & \\
    \cmidrule(lr){3-12}
    Method & Metric & S1 & S2 & S3 & S4 & S5 & S6 & S7 & S8 & S9 & S10 & Avg. \\
    \midrule
    NICE~\citep{song2024nice} & Top-1 & 7.6 & 5.9 & 6.0 & 6.3 & 4.4 & 5.6 & 5.6 & 6.3 & 5.7 & 8.4 & 6.2 \\
     & Top-5 & 22.8 & 20.5 & 22.3 & 20.7 & 18.3 & 22.2 & 19.7 & 22.0 & 17.6 & 28.3 & 21.4 \\
    \midrule
    ATM~\citep{li2024atm} & Top-1 & 10.5 & 7.1 & 11.9 & 14.7 & 7.0 & 11.1 & 16.1 & 15.0 & 4.9 & 20.5 & 11.9 \\
     & Top-5 & 26.8 & 24.8 & 33.8 & 39.4 & 23.9 & 35.8 & 43.5 & 40.3 & 22.7 & 46.5 & 33.8 \\
    \midrule
    NeuroBridge~\citep{zhang2025neurobridge} & Top-1 & 23.2 & 21.2 & 13.2 & 17.0 & 14.5 & 25.0 & 15.3 & 20.1 & 13.7 & 27.2 & 19.0 \\
     & Top-5 & 52.4 & 49.3 & 36.5 & 45.3 & 37.7 & 55.0 & 45.1 & 44.9 & 36.5 & 56.3 & 45.9 \\
    \midrule
    Shallow Align.~\citep{du2025shallow} & Top-1 & 23.5 & 30.6 & 10.0 & 19.5 & 18.1 & 22.7 & 18.6 & 17.3 & 23.0 & 34.4 & 21.8 \\
     & Top-5 & 53.2 & 60.4 & 28.1 & 48.3 & 45.2 & 49.8 & 46.0 & 46.1 & 54.8 & 62.0 & 49.4 \\
    \midrule
    SAMGA~\citep{jiang2026samga} & Top-1 & 36.3 & 42.2 & 24.7 & 34.0 & 30.0 & 35.2 & 35.1 & 28.7 & 28.1 & 49.6 & 34.4 \\
     & Top-5 & 69.8 & 71.7 & 50.7 & 66.7 & 64.3 & 67.7 & 61.0 & 59.5 & 57.0 & 79.4 & 64.8 \\
    \midrule
    SVTL~\citep{yadav2026svtl} & Top-1 & 41.5 & 38.5 & 24.5 & 39.0 & 32.5 & 35.5 & 33.5 & 32.5 & 27.5 & 48.0 & 35.3 \\
     & Top-5 & 72.0 & 73.0 & 51.0 & 71.5 & 61.0 & 64.5 & 69.0 & 58.0 & 55.5 & 80.5 & 65.6 \\
    \midrule
    \method{} (ours) & Top-1 & \textbf{62.5} & \textbf{55.5} & \textbf{56.5} & \textbf{40.5} & \textbf{56.0} & \textbf{49.0} & \textbf{52.0} & \textbf{45.5} & \textbf{54.5} & \textbf{67.5} & \textbf{54.0} \\
     & Top-5 & \textbf{90.5} & \textbf{82.5} & \textbf{90.0} & \textbf{74.0} & \textbf{84.5} & \textbf{79.5} & \textbf{81.0} & \textbf{78.0} & \textbf{84.5} & \textbf{90.0} & \textbf{83.5} \\
    \bottomrule
  \end{tabular*}
  \par\smallskip\raggedright
\end{table}

Table~\ref{tab:main} compares our method with the published results under the same LOSO protocol.
\method{} reaches 54.0\% top-1 and 83.5\% top-5 accuracy, and is the most accurate method on every held-out subject. While CHORUS~\citep{zuo2026chorus} reports the best published inductive result (36.6\%), it only reports a mean top-1 accuracy, so we chose to exclude it from the table. Our method exceeds it by 17 points.
Our base pipeline, ATM with three heads and SubjectMix but no synthetic trials, already reaches 35.3\%, on par with the best published methods, and the full recipe improves on it for every held-out subject, by 11 to 27.5 points ($p<10^{-4}$).

\subsection{Ablation study}
\label{sec:ablations}

In Table~\ref{tab:ablation}, we remove one component of the final recipe at a time.
Removing synthetic trials altogether costs 14.9 points. The other components each contribute a few points: five heads, the concept-level loss and SubjectMix each add between 2.6 and 2.8 points ($p\leq.006$), and the residual centering vector adds 2.8 points ($p=.02$). Appendix~\ref{app:noise} separates the two ingredients of synthetic trials, cohort averaging and random mean ERPs, and measures how their gain depends on the noise of the test queries.

\begin{table}[t]
  \caption{Ablations of the final recipe (top-1, \%). We remove one component at a time and report the paired difference with the full recipe over ten folds.}
  \label{tab:ablation}
  \centering
  \small
  \begin{tabular}[t]{@{}lc@{}}
    \toprule
    Removed component & $\Delta$ top-1 \\
    \midrule
    Synthetic trials & $-14.9$ \\
    Five heads $\to$ three & $-2.8$ \\
    Concept-level loss & $-2.8$ \\
    SubjectMix & $-2.6$ \\
    Scalp rotations & $-1.2$ \\
    Residual centering vector & $-2.8$ \\
    \bottomrule
  \end{tabular}
\end{table}

\section{Discussion and conclusion}
\label{sec:discussion}

\paragraph{Limitations.}
Our results come from a single ten-subject dataset recorded with a 5\,Hz rapid stream; in slower paradigms, the mean ERP is not periodic, and its role may differ.
While our swaps of mean ERPs span eight architectures (Appendix~\ref{app:archs}), our circuit analysis covers ATM only.
How the nonlinearities process image content, for seen and new subjects alike, remains an open question, as does the way the random-effects model, fitted on nine mean ERPs, scales with the size of the cohort. Finally, the gain concentrates on averaged queries: with 5 repetitions per query, synthetic trials add about one point (Appendix~\ref{app:noise}), because trial noise then dominates the shift that an unknown mean ERP causes; making the augmentation robust to noisier trials is left for future work.

\paragraph{Conclusion.}
We apply the standard mechanistic interpretability toolbox to ATM to show how an EEG-to-image decoder uses the identity of the subject. The mean ERP of the subject acts as an index: electrode attention turns it into a spatial filter and broadcasts it to feed-forward gates that are largely private to each training subject. As the mean ERP of a new subject matches none of these gate sets, its embeddings end up shifted and rotated. Training on synthetic subjects, which pair cohort-averaged residuals with mean ERPs drawn from a random-effects model, greatly mitigates this failure mode: without any test data, it raises inductive LOSO top-1 accuracy on THINGS-EEG2 from 35.3\% to 54.0\%, making \method{} the most accurate published inductive method on every held-out subject.

\bibliography{references}

\appendix

\section{Training details}
\label{app:training}

\paragraph{Preprocessing.}
We use the standard THINGS-EEG2 preprocessing~\citep{song2024nice}: all 63 electrodes, epochs from $-0.2$ to 1.0\,s around image onset with baseline correction on the pre-stimulus interval, downsampling to 250\,Hz, multivariate noise normalization, and removal of target trials. Models receive the 0--1\,s window.

\paragraph{Image features.}
Each image target is the output of one block of a frozen vision model, averaged over patch tokens (class token excluded). InternViT-6B (448px, v1.5) runs with 8-bit weights.

\paragraph{Optimization.}
AdamW with weight decay $10^{-4}$, no warm-up and no gradient clipping, in 32-bit floating point. The InfoNCE temperature is learned, starting at 0.07. Auxiliary heads use dropout 0.5; heads that are new in the second stage learn at three times the base rate, and the second stage's cosine schedule ends at $10^{-6}$. All folds use the same seed.

\paragraph{Subject token.}
In the official ATM implementation, a learned subject token is prepended to the 63 electrode tokens and only the first 63 outputs enter the convolutional stem.
Because the token table is indexed 0--9 while subject ids run 1--10, the per-subject tokens are mostly untrained, and evaluating held-out subjects with the trained shared token gives the same accuracy as their own-index token (35.2\% vs.\ 35.3\%).
Our recipe therefore uses one shared token for all subjects, which changes top-1 accuracy by $+0.1$ points over ten folds.

\section{Mean-ERP swaps across eight encoders}
\label{app:archs}

\begin{table}[h]
  \centering
  \caption{Mean-ERP swaps across eight encoders (top-1, \%). Seen subjects: own mean ERP or that of another training subject. Held-out subjects: own mean ERP or the training average $\K$. REVE is trained from random initialization.}
  \label{tab:archs}
  \small
  \begin{tabular}{lccccc}
    \toprule
    & \multicolumn{3}{c}{Seen subject} & \multicolumn{2}{c}{Held-out subject} \\
    \cmidrule(lr){2-4}\cmidrule(lr){5-6}
    Encoder & own & other & $\Delta$ & own & average $\K$ \\
    \midrule
    Squeezeformer & 69.7 & 59.4 & $-10.3$ & 36.5 & 39.2 \\
    TSConv & 64.7 & 50.0 & $-14.7$ & 35.7 & 36.7 \\
    EEGConformer & 58.1 & 33.9 & $-24.2$ & 26.9 & 30.4 \\
    EEGProject & 65.0 & 37.5 & $-27.5$ & 27.5 & 34.1 \\
    ATM & 71.6 & 38.7 & $-32.9$ & 35.2 & 39.8 \\
    EEGNet & 60.9 & 25.7 & $-35.2$ & 25.1 & 31.3 \\
    REVE~\citep{elouahidi2025reve}, electrode + time tokens & 68.6 & 22.7 & $-45.9$ & 31.0 & 36.6 \\
    LaBraM~\citep{jiang2024labram} (pretrained) & 79.4 & 24.8 & $-54.6$ & 31.9 & 38.0 \\
    \bottomrule
  \end{tabular}
\end{table}

\section{Output clouds of new subjects}
\label{app:drift}

\begin{figure}[t]
  \centering
  \includegraphics[width=\linewidth]{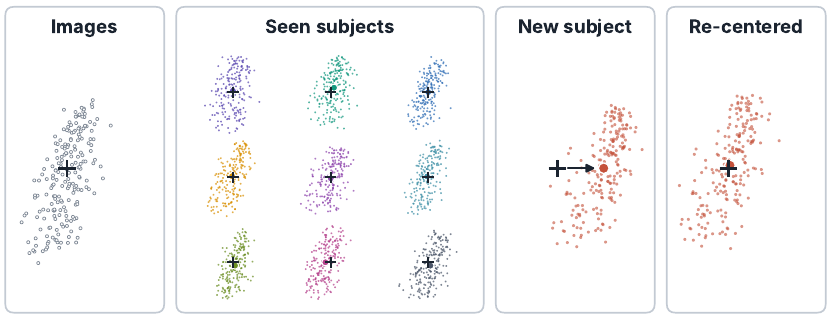}
  \caption{L2-normalized output embeddings of the base model (fold 1, main head), projected on the direction from the mean embedding of the seen subjects ($+$) to that of the new subject, and on the main within-subject direction orthogonal to it. Large dots mark the mean of each subject, and the nine seen subjects are overlaid. Re-centered: the mean of the new subject moved onto $+$.}
  \label{fig:drift}
\end{figure}

Figure~\ref{fig:drift} shows where the outputs of the base model fall for seen and new subjects.
The cloud of each seen subject is centered close to the common center, whereas the cloud of the new subject keeps a similar shape but sits away from it.
Moving its mean back onto the common center with its own unlabeled test trials, a diagnostic that our method does not use, raises the top-1 accuracy of this three-head model from 35.3\% to 53.3\% over ten folds (33.4\% to 48.9\% for the single-head ATM of Section~\ref{sec:analysis}); the residual centering vector of Section~\ref{sec:method} estimates the shared part of this shift from training data alone.

\section{Electrode attention by subject}
\label{app:attention}

\begin{figure}[p]
  \centering
  \includegraphics[width=\linewidth]{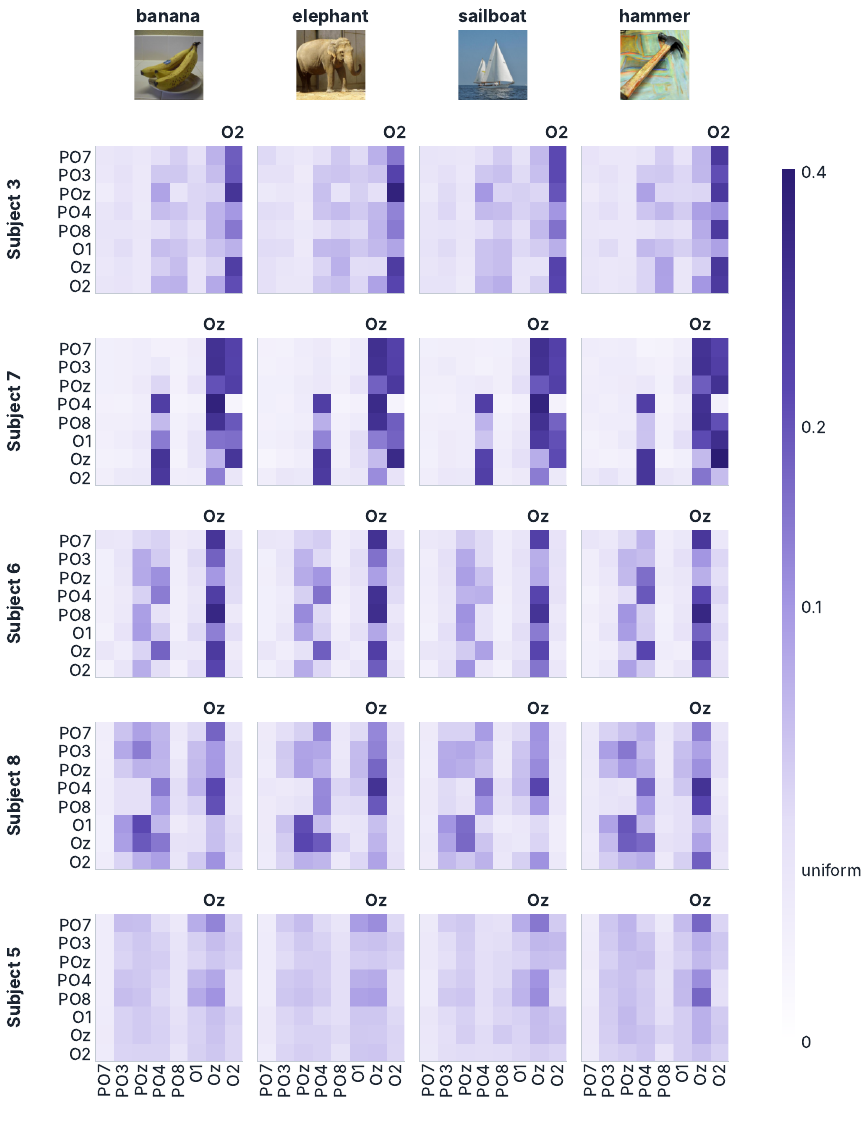}
  \caption{Electrode attention of ATM for five training subjects (rows) and four test images (columns), on the eight parieto-occipital and occipital electrodes (single-head ATM, fold 1, four heads averaged). Rows of each map: attending electrode; columns: attended electrode. Above each map: its most-attended electrode.}
  \label{fig:attention}
\end{figure}

Figure~\ref{fig:attention} shows the attention maps behind Section~\ref{sec:attention}.
Within a row, the four images produce almost the same map, whereas the maps change from one subject to the next, both in the electrode that receives most of the attention and in how concentrated this attention is.
This is the pattern one expects if the map is computed from the mean ERP of the subject, which is the same for every image.

\section{Scale of random mean ERPs}
\label{app:keysize}

Mean ERPs drawn with a uniformly random scale, $\K+u\,G$ with $u\sim U(0,a)$, trade inductive accuracy against re-centered accuracy: from $a=1$ to $a=4$, top-1 accuracy with the residual centering vector rises from 51.0\% to 54.5\% while the re-centered score falls from 59.3\% to 55.6\% (ten folds, an earlier fine-tuned variant of the recipe).
Under the parameter-free matrix-normal draw, the squared Frobenius norm concentrates tightly (5--95\% range 0.98 to 1.03 times its expectation), and the same variant reaches 53.8\%, within one point of the best tuned scale.

\section{Ingredients of synthetic trials}
\label{app:noise}

Synthetic trials act through two mediums: cohort averaging, which lowers the noise of the residuals to a level closer to the test set, and random mean ERPs which improve generalization to new subjects. To separate them, we retrain the second stage on folds 1 to 5 with only one of the two. Synthetic trials that keep the cohort-averaged residual but always carry $\K$ reach 42.0\%, those that carry a random mean ERP on the residual of a single subject reach 46.8\%, and those with neither reach 40.3\%, against 53.3\% for the full recipe on these folds. While both ingredients help, the random mean ERPs carry the larger share.
The noise of the test queries matters as well: the gain of synthetic trials shrinks from 14.9 points with 80 repetitions per query to 8.6, 4.8 and 1.2 points with 20, 10 and 5 repetitions. With few repetitions, trial noise dominates the displacement that an unknown mean ERP causes, which is the part that synthetic subjects correct.

\end{document}